\ifdefined\pdfsuppressptexinfo\pdfsuppressptexinfo=15\fi
\ifdefined\pdfinfoomitdate\pdfinfoomitdate=1\fi
\ifdefined\pdftrailerid\pdftrailerid{}\fi
\documentclass{article}

\usepackage{microtype}
\usepackage{graphicx}
\usepackage{booktabs}
\usepackage{array}
\usepackage{xcolor}
\definecolor{linkblue}{rgb}{0.08,0.22,0.52}
\usepackage[colorlinks=true,linkcolor=linkblue,citecolor=linkblue,urlcolor=linkblue]{hyperref}
\hypersetup{
  pdftitle={Square-Root Revenue Loss of Approximate Correlated Equilibria in First-Price Auctions},
  pdfauthor={Siddharth Agrawal},
  pdfsubject={Preprint}
}
\usepackage{amsmath,amssymb,amsthm,mathtools}
\usepackage[margin=1in]{geometry}
\usepackage{natbib}

\theoremstyle{plain}
\newtheorem{theorem}{Theorem}
\newtheorem{corollary}{Corollary}
\newtheorem{conjecture}{Conjecture}
\theoremstyle{definition}
\newtheorem{definition}{Definition}

\newcommand{\eps}{\varepsilon}
\newcommand{\E}{\mathbb{E}}
\renewcommand{\P}{\Pr}
\newcommand{\Bk}{\mathcal{B}_k}
\newcommand{\Loss}{\mathrm{L}}

\title{Square-Root Revenue Loss of Approximate Correlated Equilibria in First-Price Auctions}
\author{Siddharth Agrawal\\[14pt]\href{mailto:sa6740@nyu.edu}{sa6740@nyu.edu}}
\date{}

\begin{document}

\maketitle

\begin{abstract}
When bidders in a repeated first-price auction run no-swap-regret algorithms, their empirical play is an approximate correlated equilibrium, so the seller's revenue after finitely many rounds is bounded below by the worst revenue of an $\eps$-approximate correlated equilibrium. For bid grid $1/k$, Ipsen and Skoulakis proved that this revenue is at least $v_2 - \Theta(1/k) - \Theta(\eps k^2)$, where $v_2$ is the second-highest value, and conjectured that the right bound is $v_2 - \Theta(1/k) - \Theta(\eps)$. We disprove the conjecture and find the correct rate. Every $\eps$-approximate correlated equilibrium has revenue at least $v_2 - 2/k - 2\sqrt{2 v_2 \eps}$, for any number of bidders. Conversely, two bidders with equal values have an explicit $\eps$-approximate Nash equilibrium with revenue at most $v_2 - 2\sqrt{2 v_2 \eps} + 2\eps + 4/k$. The worst loss is therefore $\Theta(\min\{v_2, 1/k + (v_2\eps)^{1/2}\})$, with the exact leading constant $2\sqrt{2v_2\eps}$ when $1/k \ll (v_2\eps)^{1/2}$ and $\eps \ll v_2$, and its ratio to the conjectured $1/k + \eps$ reaches $\sqrt{2k} + O(1)$. On fine grids we obtain the sharp leading constant for any fixed number of bidders with equal values. For two distinct fixed values the worst loss is instead of order $\eps\log(1/\eps)$ when $1/k\le\eps$ and $v_2>0$. The proofs rest on a discrete Gr\"onwall inequality for the distribution of the price.
\end{abstract}

\section{Introduction}
\label{sec:intro}

Display advertising moved from second-price to first-price auctions within a few years \citep{paesleme2020why,despotakis2021first}, and bids in these markets are increasingly set by learning algorithms \citep{nekipelov2015econometrics,weed2016online,feng2018learning,han2025optimal}. In a first-price auction, unlike a second-price auction, truthful bidding is not optimal \citep{vickrey1961counterspeculation,krishna2009auction}, so the revenue depends on how the bidders' learning algorithms interact \citep{kolumbus2022auctions,banchio2022artificial,deng2022nash}. A clean way to study this interaction is through swap regret. If every bidder has swap regret $o(T)$, then the empirical distribution of the bid profiles approaches the set of correlated equilibria \citep{aumann1974subjectivity,foster1997calibrated,hart2000simple,blum2007external}. With a continuum of bids, \citet{feldman2016correlated} showed that every correlated equilibrium of the first-price auction with complete information earns at least the second-highest value $v_2$.

After $T$ rounds the empirical play is only an $\eps$-approximate correlated equilibrium, with $\eps$ equal to the average swap regret. \citet{ipsen2026revenue} asked how much revenue such approximate equilibria can lose in the discrete auction with bid grid $\Bk = \{0, 1/k, \dots, 1\}$. They proved that the expected revenue of every $\eps$-approximate correlated equilibrium is at least $v_2 - 3/k - \Theta(\eps k^2)$, gave an $\eps$-approximate correlated equilibrium with revenue $1 - \Theta(1/k) - \Theta(\eps)$ when $v_1 = v_2 = 1$, and closed with the following conjecture \citep[Section~5]{ipsen2026revenue}.

\begin{conjecture}[\citealp{ipsen2026revenue}]
\label{conj:is}
``Specifically, Theorem 2.6 establishes a bound of $v_2-\Theta(1/k)-\Theta(k^2\cdot\epsilon)$, whereas Theorem 2.8 provides a bound of $v_2 -\Theta(1/k) -\Theta(\epsilon)$. Since our experimental evaluations indicate faster convergence rates than the ones predicted by Theorem 2.6, we conjecture that the right bound is the one given in Theorem 2.8.''
\end{conjecture}

We read the conjecture as follows: there are absolute constants $C_1, C_2$ such that every $\eps$-approximate correlated equilibrium of every discrete first-price auction has expected revenue at least $v_2 - C_1/k - C_2\eps$. This is the weakest reading consistent with the quoted bound, so a counterexample to it refutes every stronger reading.

\paragraph{Our results.}
We show that the conjecture is false and determine the worst-case revenue loss up to lower-order terms.
\begin{itemize}
\item For any number of bidders and any values, every $\eps$-approximate correlated equilibrium has revenue at least
\[
v_2 - \frac{2}{k} - \min\bigl\{2\eps k v_2,\, 2\sqrt{2\eps v_2}\bigr\}
\]
(Theorem~\ref{thm:upper}). At zero swap regret this gives $v_2 - 2/k$, which is attained.
\item For two bidders of equal value we give an explicit family of product distributions, indexed by the top bid, with swap regret at most $c^2/2$ and revenue loss $2c - c^2$ (Theorem~\ref{thm:family}).
\item Combining the two bounds determines the worst revenue loss over all instances with second-highest value $v_2$: for $\eps \le v_2/2$ it equals $2\sqrt{2v_2\eps}$ up to an additive $2\eps + 4/k$, and over all parameters it has order $\min\{v_2, 1/k + \sqrt{v_2\eps}\}$ (Theorem~\ref{thm:frontier}).
\item For $t$ bidders of equal value we determine the worst loss to within $2t/k$, identifying the leading constant for every fixed $t$ (Theorem~\ref{thm:tied}). With two distinct fixed positive values the worst loss drops to order $\eps\log(1/\eps)$ when $1/k\le\eps\to0$. We also determine the rate on coarser grids (Theorem~\ref{thm:unequal}).
\item At $\eps = 1/k$ the worst loss exceeds the conjectured $1/k + \eps$ by at least $\sqrt{2k} - 3$, and over all $\eps$ the worst ratio lies in $[\sqrt{2k} - 3, \sqrt{2k} + 2]$ (Corollary~\ref{cor:refute}). For learners with swap regret $\tilde O(\sqrt{kT})$, the number of rounds needed for revenue within $2/k + \eta$ of $v_2$ improves from $\tilde O(k^5/\eta^2)$ to $\tilde O(\min\{k/\eta^4, k^3/\eta^2\})$ (Corollary~\ref{cor:learning}).
\end{itemize}
The conjecture fails whenever $k^{-2} \ll \eps \ll 1$, and holds up to constants only when $\eps = O(1/k^2)$ or $\eps = \Omega(1)$. The correct form of the conjectured bound is $v_2 - O(1/k) - O(\sqrt{v_2\eps})$.

Table~\ref{tab:comparison} compares the bounds. For grids up to $k=64$, Section~\ref{sec:numerics} checks the regret and loss of the rounded numerical solutions in exact arithmetic.

\begin{table*}[t]
\centering
\caption{Revenue loss in first-price auctions on a grid of step $1/k$. The loss is $v_2$ minus expected revenue. An upper bound holds for every equilibrium in the stated setting, while ``attains'' refers to an explicit example.}
\label{tab:comparison}
\vskip 0.08in
\begin{footnotesize}
\renewcommand{\arraystretch}{1.25}
\setlength{\tabcolsep}{5pt}
\begin{tabular}{@{}lll>{\raggedright\arraybackslash}p{4.7cm}@{}}
\toprule
Reference & Setting & Equilibria & Bound on the revenue loss \\
\midrule
\citet{feldman2016correlated} & continuous bids & exact CE & at most $0$ \\
\citet[Thm.~2.5]{ipsen2026revenue} & grid $1/k$ & exact CE & at most $4/k$ \\
\citet[Thm.~1.4]{ipsen2026revenue} & grid $1/k$ & $\eps$-CE & at most $\Theta(1/k) + \eps k^{\mathrm{poly}(\log k)}$ \\
\citet[Thm.~2.6]{ipsen2026revenue} & grid $1/k$ & $\eps$-CE & at most $3/k + \Theta(\eps k^2)$ \\
\citet[Thm.~2.8]{ipsen2026revenue} & grid $1/k$, $v_1 = v_2 = 1$ & $\eps$-CE & attains $\Theta(1/k) + \Theta(\eps)$ \\
\citet[Sec.~5]{ipsen2026revenue} & grid $1/k$ & $\eps$-CE & conjectured: at most $\Theta(1/k) + \Theta(\eps)$ \\
\midrule
Theorem~\ref{thm:upper} & grid $1/k$, any $n$ & $\eps$-CE & at most $2/k + \min\{2\eps k v_2,\ 2\sqrt{2 v_2 \eps}\}$ \\
Theorems~\ref{thm:family} and~\ref{thm:frontier} & grid $1/k$, $v_1 = v_2$ & $\eps$-approx.\ Nash & attains $\max\{2/k,\ 2\sqrt{2v_2\eps} - 2\eps - 4/k\}$ for $\eps \le v_2/2$ \\
Theorem~\ref{thm:tied} & $n=t$, all values $w$ & $\eps$-CE & worst loss $ty-t\eps+O(t/k)$ for $\eps\le (t-1)w/t$, with $y$ as in Theorem~\ref{thm:tied} \\
Theorem~\ref{thm:unequal} & $n=2$, $V>w>0$ fixed & $\eps$-CE & worst loss $\Theta_{V,w}(\eps\log(1/\eps))$ for $1/k\le\eps\to0$ \\
\bottomrule
\end{tabular}
\end{footnotesize}
\vskip -0.05in
\end{table*}

\section{Related work}
\label{sec:related}

Learning to bid in repeated auctions has been studied for second-price auctions \citep{weed2016online}, for revenue-maximizing auctions \citep{nedelec2019learning}, for first-price auctions \citep{feng2018learning,han2025optimal}, and under budgets \citep{balseiro2019learning,fikioris2023liquid}. Several papers study what happens when all bidders learn at once. \citet{feng2021convergence} prove that after an exploration phase, learning bidders bid the Bayes-Nash equilibrium of a first-price auction with two bidders and uniform values. \citet{deng2022nash} show that mean-based algorithms converge to equilibrium in discrete first-price auctions when at least three bidders share the highest value, and in time average when exactly two do, while \citet{kolumbus2022auctions} show that when no-regret dynamics in first-price auctions converge, the price is close to the second-highest value. In experiments, Q-learning bidders can settle at low collusive bids \citep{banchio2022artificial}, dual averaging approximates Bayes-Nash equilibria of auction games \citep{bichler2023computing}, and \citet{paesleme2024complex} find bi-stability, periodic orbits and quasi-periodic behavior in autobidding dynamics. On the equilibrium side, \citet{dutting2014mechanisms} characterize exact correlated equilibria of single-item auctions, \citet{feldman2016correlated} study their correlated and coarse correlated equilibria, and \citet{ahunbay2025uniqueness} study uniqueness of Bayesian coarse correlated equilibria. Welfare guarantees for no-regret play, as opposed to revenue, follow from smoothness \citep{syrgkanis2013composable,roughgarden2015intrinsic,hartline2015noregret,roughgarden2017price}. Fast swap-regret algorithms \citep{blum2007external,anagnostides2022near,anagnostides2022uncoupled,dagan2024external,peng2024fast} set $\eps$ as a function of the number of rounds; our results convert any such rate into a revenue rate. \citet{ipsen2026revenue} prove their bound by dual fitting \citep{williamson2011design} on the linear program of approximate correlated equilibria; our upper bound uses a single family of deviations and a recursion instead. Under the transformation $p_i = w - b_i$, equal-value first-price auctions are strategically equivalent to homogeneous-good Bertrand competition; \citet{baye2004price} construct continuous $\eps$-equilibria for general numbers of symmetric firms, and \citet{maiti2026revisiting} analyze equilibria of no-regret learners in discrete Bertrand games.
\citet{chemla2026square} independently disproves the same conjecture.

\section{Setting}
\label{sec:setting}

We follow \citet{ipsen2026revenue}. There are $n \ge 2$ bidders. Bidder $i$ has value $v_i \in \Bk$ and bids in $S_i = \{0, 1/k, \dots, v_i\}$. We order the bidders so that $v_1 \ge v_2 \ge \dots \ge v_n$, so $v_2$ is the second-highest value. For a bid profile $s \in S = S_1 \times \dots \times S_n$, the highest bid $r(s) = \max_j s_j$ is the price, and ties are broken uniformly at random, so bidder $i$'s utility is
\begin{equation}
\label{eq:utility}
U_i(s_i, s_{-i}) = (v_i - s_i)\,\frac{\mathbf{1}[s_i = r(s)]}{|\{j : s_j = r(s)\}|}.
\end{equation}

\begin{definition}[\citealp{ipsen2026revenue}, Definition~2.2]
\label{def:ce}
A distribution $\mu$ over $S$ is an \emph{$\eps$-approximate correlated equilibrium} ($\eps$-CE) if for every bidder $i$ and every map $\delta : S_i \to S_i$,
\[
\E_{s\sim\mu}\bigl[U_i(\delta(s_i), s_{-i})\bigr] - \E_{s\sim\mu}\bigl[U_i(s_i, s_{-i})\bigr] \le \eps .
\]
\end{definition}

The left side, maximized over $\delta$, is bidder $i$'s swap regret under $\mu$ \citep{blum2007external,cesabianchi2006prediction}. A product distribution that is an $\eps$-CE is an $\eps$-approximate Nash equilibrium in the swap sense. The expected revenue is $\E_\mu[r]$, and we call
\[
\Loss(\mu) = v_2 - \E_\mu[r]
\]
the \emph{revenue loss} of $\mu$. Two quantities of the price drive the analysis: its distribution function $G(b) = \P_\mu(r < b)$ and the expected shortfall
\begin{equation}
\label{eq:phi}
\Phi(b) = \E_\mu\bigl[(b - r)^+\bigr] = \frac1k \sum_{\ell=1}^{kb} G(\ell/k), \qquad b \in \Bk .
\end{equation}
The identity in~\eqref{eq:phi} follows by counting grid points strictly above $r$ and at most $b$. Revenue can exceed $v_2$, so the loss can be negative. Dropping these negative contributions gives
\[
\Loss(\mu) \le \Phi(v_2) \le v_2.
\]

\section{Main results}
\label{sec:results}

\begin{theorem}[Upper bound on the loss]
\label{thm:upper}
Let $n \ge 2$, $k \ge 1$, values $v_1 \ge v_2 \ge \dots \ge v_n$ in $\Bk$, $\eps \ge 0$, and let $\mu$ be an $\eps$-CE. Then
\[
\E_\mu[r] \;\ge\; v_2 - \frac2k - \min\Bigl\{2\eps k v_2,\; 2\sqrt{2 \eps v_2}\Bigr\}.
\]
More precisely, if $N = k v_2 \ge 2$, then $\Loss(\mu) \le \frac{d+1}{k} + \frac{2\eps(N-1-d)}{d}$ for every integer $1 \le d \le N-1$.
\end{theorem}

We prove Theorems~\ref{thm:upper}--\ref{thm:frontier} in Appendix~\ref{sec:proofs}. Theorem~\ref{thm:upper} sharpens the $\Theta(\eps k^2)$ error of \citet[Theorem~2.6]{ipsen2026revenue} to $\min\{2\eps k v_2, 2\sqrt{2\eps v_2}\}$ and lowers the grid constant from $3/k$ to $2/k$.

At zero swap regret, the bound $v_2 - 2/k$ is attained: with two bidders of value one, both bidding $1 - 2/k$ is a Nash equilibrium, since each earns $1/k$ and deviating to $1 - 1/k$ also earns $1/k$. This improves the exact-equilibrium bound $v_2 - 4/k$ of \citet[Theorem~2.5]{ipsen2026revenue}.

The lower-bound construction uses two bidders with value $1$ who bid independently from the same distribution. Define $\varphi_0 = 1$ and
\begin{equation}
\label{eq:phirec}
\varphi_j = \frac{2k}{k-j} - \varphi_{j-1}, \qquad 1 \le j \le k-1 .
\end{equation}
For a top bid $m/k$ with $m \in \{0, \dots, k-1\}$, let $c = 1/\varphi_m$ and let $F_m$ be the distribution on $\Bk$ with
\begin{equation}
\label{eq:family}
\P(\text{bid} \le j/k) = \begin{cases} c\,\varphi_j, & 0 \le j < m, \\ 1, & j \ge m. \end{cases}
\end{equation}

\begin{theorem}[Explicit equilibria with large loss]
\label{thm:family}
Let $k \ge 2$, $n = 2$, $v_1 = v_2 = 1$, and $m \in \{0, \dots, k-1\}$. Then $\varphi_0 \le \varphi_1 \le \dots \le \varphi_m$, $c = 1/\varphi_m$ satisfies $\max\{0, 1 - \frac{m+1}{k}\} \le c \le 1 - \frac mk$ and $c > 0$, and the product distribution $\mu_m = F_m \otimes F_m$ is a $(c^2/2)$-approximate Nash equilibrium, hence a $(c^2/2)$-CE, with
\[
\Loss(\mu_m) \;=\; 2c - c^2 .
\]
\end{theorem}

Choosing the top bid so that $c \approx \sqrt{2\eps}$ and rescaling the values yields the frontier. Let $\Loss^*(k, M, \eps)$ denote the supremum of $\Loss(\mu)$ over all $n \ge 2$, all bid-grid values with second-highest value $M$, and all $\eps$-CE $\mu$ (proved in Appendix~\ref{sec:proofs}).

\begin{theorem}[Frontier]
\label{thm:frontier}
For all $k \ge 1$, $M \in \Bk$ and $\eps \ge 0$,
\begin{align*}
\Loss^*(k, M, \eps) &\le \min\Bigl\{M,\ \tfrac2k + 2\eps k M,\ \tfrac2k + 2\sqrt{2M\eps}\Bigr\}, \\
\Loss^*(k, M, \eps) &\ge \min\Bigl\{M,\ \max\bigl\{\tfrac2k,\ 2\sqrt{2M\eps} - 2\eps - \tfrac4k\bigr\}\Bigr\}.
\end{align*}
In particular, with $\Psi = \min\{M, 1/k + \sqrt{M\eps}\}$,
\[
(1/3)\,\Psi \;\le\; \Loss^*(k, M, \eps) \;\le\; 2\sqrt2\, \Psi ,
\]
and if $2/k \le M$ and $\eps \le M/2$, then $\bigl|\Loss^*(k, M, \eps) - 2\sqrt{2M\eps}\bigr| \le 2\eps + 4/k$.
\end{theorem}

The proof is in Appendix~\ref{sec:proofs}. The lower bound is attained by two bidders of equal value $M$, so this single instance matches the general frontier up to the stated additive errors. When $1/k \ll \sqrt{M\eps}$ and $\eps \ll M$, the leading term dominates the additive error, giving $2\sqrt{2M\eps}\,(1 + o(1))$ with the exact constant.

\begin{corollary}[The conjecture fails]
\label{cor:refute}
For every $k \ge 2$, the two-bidder auction with $v_1 = v_2 = 1$ has a $(1/k)$-CE with expected revenue at most $1 - 2\sqrt{2/k} + 6/k$, so that
\[
\frac{\Loss(\mu)}{1/k + \eps} \;\ge\; \sqrt{2k} - 3 \qquad \text{at } \eps = 1/k .
\]
Moreover, $\sqrt{2k} - 3 \le \sup_{0 < \eps \le 1/2} \Loss^*(k, 1, \eps)/(1/k + \eps) \le \sqrt{2k} + 2$. Hence no constants $C_1, C_2$ make Conjecture~\ref{conj:is} true: it fails as soon as $2\sqrt{2k} > C_1 + C_2 + 6$.
\end{corollary}

\begin{proof}
Applying Theorem~\ref{thm:frontier} with $M = 1$ and $\eps = 1/k \le 1/2$ yields an equilibrium with loss at least $2\sqrt{2/k} - 6/k$; dividing by $1/k + \eps = 2/k$ gives the lower ratio. For the upper ratio, since $\Loss^* \le 2/k + 2\sqrt{2\eps}$ and $1/k + \eps \ge 2\sqrt{\eps/k}$, we obtain
\[
\frac{\Loss^*(k, 1, \eps)}{1/k + \eps} \;\le\; \frac{2/k}{1/k} + \frac{2\sqrt{2\eps}}{2\sqrt{\eps/k}} \;=\; 2 + \sqrt{2k}.
\]
If $\E[r] \ge 1 - C_1/k - C_2\eps$ held at $\eps = 1/k$, then the loss would be at most $(C_1+C_2)/k$, contradicting $2\sqrt{2/k} - 6/k$ once $2\sqrt{2k} > C_1 + C_2 + 6$.
\end{proof}

The same computation shows where the conjectured bound does hold. Since $\Loss^* \le 2/k + 2\eps k$ and $\Loss^* \le 1$, the ratio $\Loss^*/(1/k + \eps)$ stays bounded when $\eps k^2 = O(1)$ or $\eps = \Omega(1)$, and by Theorem~\ref{thm:frontier} it tends to infinity whenever $\eps k^2 \to \infty$ and $\eps \to 0$.

\paragraph{Several bidders at the top.}
Theorem~\ref{thm:upper} uses deviations of two bidders with equal weight. When more bidders have high values, or when $v_1 > v_2$, a weighted sum of the same deviations gives a faster rate, and the explicit family extends to equal values.

\begin{theorem}[Several top bidders]
\label{thm:tied}
Let $2 \le t \le n$ and $\eps \ge 0$.
\begin{enumerate}
\item[(a)] Let $\lambda$ be either $\frac{1}{t-1}$ or, when $v_t > 0$, $\lambda_v = v_1^{-1}\big/\sum_{i=2}^{t} v_i^{-1}$. Every $\eps$-CE satisfies
\[
\E[r] \ge v_t - \frac2k - 2\bigl((1 + \lambda^{-1})\eps\bigr)^{1/(1+\lambda)}\, v_t^{\lambda/(1+\lambda)} .
\]
More precisely, if $N=kv_t\ge2$, then for every integer $1\le d<N$,
\[
v_t-\E[r]\le \frac{d+1}{k}+(1+\lambda^{-1})\eps\left[\left(\frac{N-1}{d}\right)^\lambda-1\right].
\]
\item[(b)] Let $k \ge 2$ and $n = t$, with all values equal to $1$. For every $m \in \{0, \dots, k-2\}$ there are $c \in [1 - \frac{m+1}{k}, 1 - \frac mk]$ and a distribution on bids at most $m/k$ whose $t$-fold product is a $\frac{t-1}{t}c^{t/(t-1)}$-approximate Nash equilibrium with loss exactly $tc - (t-1)c^{t/(t-1)}$.
\item[(c)] Let $w=v_t>0$. For $0\le\eps\le (t-1)w/t$, put
\[
y=\left(\frac{t\eps}{t-1}\right)^{(t-1)/t}w^{1/t}.
\]
Every $\eps$-CE satisfies $w-\E[r]\le ty-t\eps+2/k$. If $n=t$ and all values equal $w$, some $\eps$-CE has loss at least $ty-t\eps-2t/k$. For larger $\eps$ the worst loss in this equal-value auction is $w$.
\end{enumerate}
\end{theorem}

For fixed $t$ and $w$, as $\eps\to0$ with $ky\to\infty$, the worst loss for $t$ equal bidders is asymptotic to $ty$. At $t=2$ this recovers the constant in Theorem~\ref{thm:frontier}. The proof in Appendix~\ref{app:tied} keeps the constant term in the recursion until the last step.

For two unequal values, fixed weights in part~(a) give an exponent strictly between one half and one. Letting the higher bidder's probability of raising its bid depend on the recommendation gives a sharper answer.
\begin{theorem}[Two unequal values]\label{thm:unequal}
Let $n=2$, $V=v_1>w=v_2>0$, $\Delta=V-w$ and $h=1/k\le\min\{w/2,\Delta/4\}$. Write $\Loss^*_{V,w}$ for the largest loss over $\eps$-CE of this auction. For every $\eps\ge0$,
\[
\frac{\Delta-h}{V}\,S\le \Loss^*_{V,w}\le(16e^{4w/\Delta}+5)S,
\qquad S=h\sum_{m=1}^{kw-1}\min\left\{1,\frac{\eps}{mh}\right\}.
\]
\end{theorem}
Thus exact equilibria lose nothing in the worst case. For $0<\eps\le w$ the worst loss is
\[
\Theta_{V,w}\!\left(\eps\left[1+\log\frac{w}{\max\{h,\eps\}}\right]\right).
\]
The constants depend on the value gap $\Delta = V - w$: the upper factor $16e^{4w/\Delta} + 5$ grows as $\Delta \to 0$, where the fixed-gap regime gives way to the equal-value square-root rate. Intuitively, when $\Delta > 0$ is fixed, raising bidder~$1$'s low bid $s_1$ to $b$ with recommendation-dependent probability $\alpha(s_1) = (w - s_1)/(V - s_1)$ rescales bidder~$1$'s surplus to match value $w$; this damps the discrete Gr\"onwall recursion so that $(w - b)G(b) = O_{V,w}(\eps)$ uniformly across grid points, and summing $G(b) \le \min\{1, O_{V,w}(\eps/(w - b))\}$ yields the harmonic sum $S$ and the $\eps\log(1/\eps)$ rate. The matching lower bound uses independent bids (Appendix~\ref{app:unequal}).

\paragraph{Consequence for learning bidders.}
If bidder $i$ plays $s_i^1, \dots, s_i^T$ and its realized swap regret
\[
\max_\delta \sum_{\tau=1}^T \bigl[U_i(\delta(s_i^\tau), s_{-i}^\tau) - U_i(s^\tau)\bigr]
\]
is at most $R(T)$, then the empirical distribution of $s^1, \dots, s^T$ is an $(R(T)/T)$-CE by Definition~\ref{def:ce}, and its revenue is the time-averaged revenue.

\begin{corollary}[Rounds needed]
\label{cor:learning}
If every bidder's realized swap regret after $T$ rounds is at most $R(T)$, then
\[
\frac1T\sum_{\tau=1}^T r(s^\tau) \;\ge\; v_2 - \frac2k - \min\Bigl\{\frac{2kv_2R(T)}{T},\ 2\sqrt{\frac{2v_2R(T)}{T}}\Bigr\}.
\]
If $R(T) \le C\sqrt{kT\log k}$, the time-averaged revenue is at least $v_2 - 2/k - \eta$ once
\[
T \ge C^2 v_2^2\, k\log k \cdot \min\{64/\eta^4,\, 4k^2/\eta^2\}.
\]
\end{corollary}

Appendix~\ref{sec:proofs} gives the proof. The swap-regret rate $O(\sqrt{kT\log k})$ holds in expectation for the external-to-swap-regret reduction \citep{blum2007external} with $k+1$ actions, and with high probability after a concentration step \citep[Theorem~2.3]{ipsen2026revenue}.

By comparison, \citet[Corollary~2.7]{ipsen2026revenue} required $\tilde O(k^5/\eta^2)$ rounds for revenue within $3/k + \eta$ of $v_2$, which is strictly larger than $k^3/\eta^2$ (for all $\eta$) and strictly larger than $k/\eta^4$ whenever $\eta > 1/k^2$; between our two regimes, $k/\eta^4 < k^3/\eta^2$ whenever $\eta > 1/k$. Theorem~\ref{thm:frontier} shows that the square root in Corollary~\ref{cor:learning} cannot be removed by any argument relying solely on the $\eps$-CE property, though whether specific swap-regret dynamics reach such equilibria remains open (Section~\ref{sec:discussion}).

\section{Proof strategy}
\label{sec:strategy}

Both bounds come from one inequality about the price. Fix a threshold $b \le v_2$ on the grid and let bidders $1$ and $2$ use the swap $\delta_b(s) = \max\{s, b\}$, which raises every bid below $b$ to $b$. When the price is below $b$, the deviating bidder wins alone at price $b$ and earns $v_i - b$. Summed over the two bidders, the utility given up is at most $v_1 - r$ on that event, because at most one unit of the item is shared between them. Comparing gains with losses gives
\begin{equation}
\label{eq:key}
(v_2 - b)\, G(b) \;\le\; 2\eps + \Phi(b) \qquad \text{for all } b \in \Bk,\ b \le v_2 .
\end{equation}
In words, the price can stay below $b$ with probability more than about $\eps/(v_2 - b)$ only if it already fell short of $b$ by a lot on average. Since $G$ is the discrete derivative of $\Phi$, \eqref{eq:key} is a discrete Gr\"onwall inequality. Its continuous version $(v_2 - b)\Phi'(b) \le 2\eps + \Phi(b)$ integrates to $\Phi(b) \le 2\eps b/(v_2 - b)$, which is small except near $v_2$. Stopping the integration at distance $d$ below $v_2$ and paying at most $d$ for the last stretch gives a loss of at most $d + 2\eps v_2/d$, minimized at $d = \sqrt{2\eps v_2}$. This is where the square root comes from. In the discrete proof the recursion telescopes exactly (Appendix~\ref{sec:proofs}). With $t$ bidders at the top, summing the same swap over all of them gives $(t-1)(v_t - b)G(b) \le t\eps + \Phi(b)$. The factor $t - 1$ slows the growth of $\Phi$ to $(v_t/(v_t - b))^{1/(t-1)}$, and the same stopping argument gives the exponent $(t-1)/t$ of Theorem~\ref{thm:tied}.

The lower bound shows that~\eqref{eq:key} is nearly an equality for the right distribution. In the continuous analogue, two bidders with value one each bid from the distribution function $F(b) = c/(1-b)$ on $[0, 1-c]$, with a point mass of size $c$ at zero. This continuous construction is the auction counterpart (via $p_i = w - b_i$) of the continuous $\eps$-equilibrium price-dispersion family of \citet[Proposition~1]{baye2004price}, which extends to arbitrary numbers of symmetric firms $t \ge 2$; our contribution here is the matching universal $\eps$-CE upper bounds, the discrete tie-adjusted constructions on $\Bk$ with full swap-regret accounting, uniform finite-grid error bounds, and the unequal-value characterization. Every nonzero bid earns $c$ in expectation (winning with probability $F(b)$ at price $b$), whereas bidding zero ties with probability $c$ and earns $c/2$, giving swap regret
\[
c \cdot \frac{c}{2} \;=\; \frac{c^2}{2}.
\]
Because the two utilities sum to $1 - r$, the loss $1 - \E[r]$ equals the total utility $2(c - c^2/2) = 2c - c^2$. Setting $c = \sqrt{2\eps}$ yields loss $2\sqrt{2\eps} - 2\eps$, matching the leading term of Theorem~\ref{thm:upper}. On the bid grid, the indifference condition becomes the recursion~\eqref{eq:phirec}; verifying that it defines a valid distribution gives the exact loss $2c - c^2$ by the same utility count.

\section{Numerical verification}
\label{sec:numerics}

For two bidders of value $1$, we minimize expected revenue numerically over all $\eps$-CE. The relaxation of \citet[Definition~3.1]{ipsen2026revenue} allows a gain of $\eps$ for each individual bid substitution. We impose the stronger constraint of Definition~\ref{def:ce}: for each bidder, the gains from the best substitutions across all recommended bids must sum to at most $\eps$. For each bidder, let $g_{ab}$ denote the expected gain from replacing $a$ by $b$, including the probability of receiving $a$. We use one nonnegative variable $z_a$ per recommendation and impose
\[
 g_{ab}\le z_a\quad\text{for all }a,b,\qquad \sum_a z_a\le\eps.
\]

We round the computed probabilities to multiples of $2^{-40}$ and recompute swap regret $\eps'$ and loss $\Loss'$ in exact integer arithmetic. This verifies feasibility at $\eps'$ and the reported loss, not optimality. Table~\ref{tab:lp} compares these solutions with the member of the family of Theorem~\ref{thm:family} having the largest $c$ subject to $c^2/2 \le \eps$. Exact rational evaluation gives swap regret $c^2/2$ in every row.

\begin{table*}[t]
\centering
\caption{Exact rational equilibria for two bidders with value $1$. Left: numerical solution of the revenue minimization problem, rounded and evaluated exactly. Middle: the member of the family of Theorem~\ref{thm:family} with the largest $c$ such that $c^2/2 \le \eps$. Right: the upper bound of Theorem~\ref{thm:upper} at $\eps'$. Every computed loss lies below the upper bound, and the ratio to the conjectured $1/k + \eps'$ grows with $k$.}
\label{tab:lp}
\vskip 0.08in
\begin{footnotesize}
\renewcommand{\arraystretch}{1.15}
\setlength{\tabcolsep}{5pt}
\begin{tabular}{@{}rl|rrr|rrr|r@{}}
\toprule
$k$ & target $\eps$ & LP $\eps'$ & LP $\Loss'$ & $\Loss'/(1/k + \eps')$ & family $c$ & family $c^2/2$ & family loss & Theorem~\ref{thm:upper} at $\eps'$ \\
\midrule
8 & $k^{-1}$ & 0.125 & 0.7553 & 3.021 & 0.4585 & 0.1051 & 0.7068 & 1.2500 \\
16 & $k^{-1}$ & 0.0625 & 0.5842 & 4.674 & 0.3503 & 0.0614 & 0.5779 & 0.8321 \\
32 & $k^{-1}$ & 0.03125 & 0.4378 & 7.005 & 0.2363 & 0.0279 & 0.4167 & 0.5625 \\
64 & $k^{-1}$ & 0.0156256 & 0.3226 & 10.322 & 0.1642 & 0.0135 & 0.3015 & 0.3848 \\
\midrule
8 & $k^{-3/2}$ & 0.0441942 & 0.5306 & 3.136 & 0.2063 & 0.0213 & 0.3700 & 0.8446 \\
16 & $k^{-3/2}$ & 0.015625 & 0.3283 & 4.202 & 0.1610 & 0.0130 & 0.2960 & 0.4786 \\
32 & $k^{-3/2}$ & 0.0055244 & 0.2026 & 5.510 & 0.0808 & 0.0033 & 0.1551 & 0.2727 \\
64 & $k^{-3/2}$ & 0.0019551 & 0.1218 & 6.928 & 0.0558 & 0.0016 & 0.1084 & 0.1563 \\
\bottomrule
\end{tabular}
\end{footnotesize}
\vskip -0.05in
\end{table*}

\begin{figure}[t]
\centering
\includegraphics[width=0.75\textwidth]{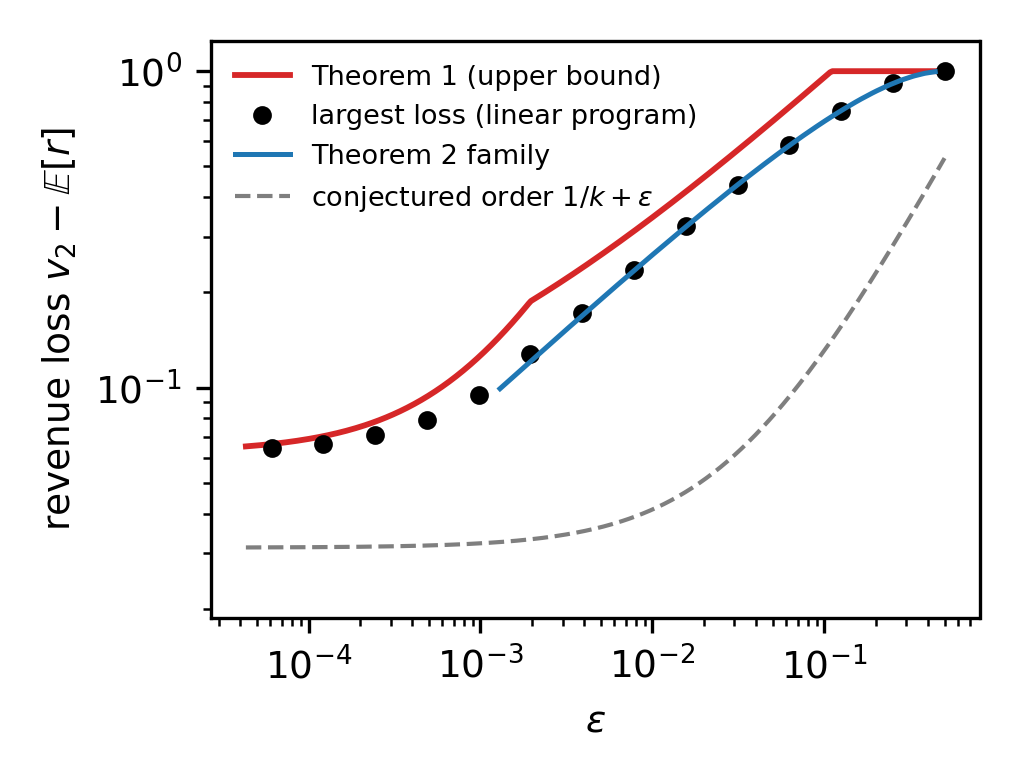}
\caption{Numerically computed LP optimum over $\eps$-CE for two bidders with value $1$ and grid $1/32$ (linear program, dots), the explicit equilibria of Theorem~\ref{thm:family} (blue), the upper bound of Theorem~\ref{thm:upper} (red) and the conjectured order $1/k + \eps$ (dashed), on logarithmic axes.}
\label{fig:loss}
\end{figure}

At $\eps = 1/k$, the ratio $\Loss'/(1/k + \eps')$ grows from $3.021$ at $k = 8$ to $10.322$ at $k = 64$, tracking $\sqrt{k}$ as Corollary~\ref{cor:refute} predicts, while Theorem~\ref{thm:upper} holds in every row. Figure~\ref{fig:loss} plots the full curve at $k = 32$: the explicit family tracks the numerically computed LP optimum, both grow like $\sqrt\eps$, and the optimum flattens at $2/k$ as $\eps \to 0$.

With three bidders of value one at $\eps = 1/k$, the computed losses are $0.6196$, $0.4353$, and $0.3486$ for $k = 8, 16, 24$. Their ratios to $1/k + \eps'$ are $2.478$, $3.482$, and $4.184$, confirming the failure of the conjecture for three bidders while staying below the Theorem~\ref{thm:tied}(c) upper bounds $0.858$, $0.557$, and $0.431$.

\section{Discussion and limitations}
\label{sec:discussion}

The revenue loss of $\eps$-approximate correlated equilibria in the discrete first-price auction is $\Theta(\min\{v_2, 1/k + \sqrt{v_2\eps}\})$ in the worst case, with leading term $2\sqrt{2v_2\eps}$. The square root comes from the near-equality case of the Gr\"onwall inequality~\eqref{eq:key}: bidders who are almost indifferent over a wide range of bids, and whose only loss is a tie at zero, keep the price spread out far below $v_2$. Three questions remain open.

\paragraph{Dependence on the instance.} Theorems~\ref{thm:tied} and~\ref{thm:unequal} distinguish equal values from a fixed gap between two bidders. With more bidders, even those below $v_2$ can gain by raising their bids when the price is low. How does the worst loss depend on the full value profile?

\paragraph{Specific dynamics.} Our equilibria have product form and are reached by no particular algorithm. Whether swap-regret dynamics \citep{blum2007external,peng2024fast} lose revenue of order $\sqrt\eps$ or of order $\eps$ along their trajectories is open. \citet[Section~4]{ipsen2026revenue} report experiments in which the dynamics converge faster than their Theorem~2.6 predicts, which is what motivated their conjecture.

\paragraph{Private values.} \citet{ipsen2026revenue} also raise the Bayesian setting with i.i.d.\ values. Inequality~\eqref{eq:key} uses only one deviation per bidder and no structure of the values beyond their order, so extending it to type-dependent deviations is a natural next step.

\bibliography{references}
\bibliographystyle{icml2026}

\newpage
\appendix

\section{Proofs of main results}
\label{sec:proofs}

Table~\ref{tab:app-org} summarizes the organization of the appendices.

\begin{table}[h]
\centering
\caption{Organization of the appendices.}
\label{tab:app-org}
\begin{footnotesize}
\begin{tabular}{@{}lll@{}}
\toprule
Appendix & Results proved & Core tool \\
\midrule
Appendix~\ref{sec:proofs} & Theorems~\ref{thm:upper}--\ref{thm:frontier} and Corollary~\ref{cor:learning} & Floor-deviation recursion and $\varphi_j$ family \\
Appendix~\ref{app:offgrid} & Off-grid values $v_i \in [0, 1]$ & Shifted floor recursion $N' = kv_2$ \\
Appendix~\ref{app:tied} & Theorem~\ref{thm:tied} (several bidders) & Weighted recursion and product bids \\
Appendix~\ref{app:unequal} & Theorem~\ref{thm:unequal} (two unequal values) & Randomized floor and independent bids \\
\bottomrule
\end{tabular}
\end{footnotesize}
\end{table}

\begin{proof}[Proof of Theorem~\ref{thm:upper}]
\emph{Step 1: inequality~\eqref{eq:key}.} Fix $b \in \Bk$ with $b \le v_2$, so $b \in S_1 \cap S_2$. For $i \in \{1, 2\}$ let $\delta_b(s_i) = \max\{s_i, b\}$.
If $s_i \ge b$, nothing changes.
If $s_i < b$ and $r(s) \ge b$, bidder $i$ did not win before, so its utility cannot decrease.
If $r(s) < b$, after the deviation bidder $i$ is the unique highest bidder and earns $v_i - b$. Hence
\[
\E\bigl[U_i(\delta_b(s_i), s_{-i}) - U_i(s)\bigr]
\;\ge\;
\E\bigl[\mathbf{1}[r < b]\,(v_i - b - U_i(s))\bigr].
\]
On the event $r < b$, every winner $i$ has $v_i \ge s_i = r$, and the winners share at most one unit of the item, so $U_1(s) + U_2(s) \le v_1 - r$ by $v_1 \ge v_2$ and~\eqref{eq:utility}. Summing over $i = 1, 2$ and applying Definition~\ref{def:ce} to each bidder yields
\begin{align*}
2\eps
&\;\ge\; \E\bigl[\mathbf{1}[r < b]\,(v_1 + v_2 - 2b - U_1(s) - U_2(s))\bigr] \\
&\;\ge\; \E\bigl[\mathbf{1}[r < b]\,(v_2 - b - (b - r))\bigr]
&&\text{(since $U_1 + U_2 \le v_1 - r$)} \\
&\;=\; (v_2 - b)\,G(b) - \Phi(b),
&&\text{(by~\eqref{eq:phi})}
\end{align*}
which is~\eqref{eq:key}.

\paragraph{Step 2: the recursion.} If $N = kv_2 \le 1$, then $\Loss(\mu) \le v_2 \le 1/k$ and there is nothing to prove. Assume $N \ge 2$, and set $\Phi_j = \Phi(j/k)$ and $Q_j = (N - j - 1)\,\Phi_j$. Then $\Phi_0 = Q_0 = 0$, and for every $1 \le j \le N$:
\begin{align*}
G(j/k)
&\;=\; k(\Phi_j - \Phi_{j-1})
&&\text{(by~\eqref{eq:phi})} \\
(N - j)(\Phi_j - \Phi_{j-1})
&\;\le\; 2\eps + \Phi_j
&&\text{(by~\eqref{eq:key} at $b = j/k$)} \\
(N - j - 1)\,\Phi_j - (N - j)\,\Phi_{j-1}
&\;\le\; 2\eps \\
Q_j - Q_{j-1}
&\;\le\; 2\eps.
&&\text{(substituting $Q_j = (N - j - 1)\,\Phi_j$)}
\end{align*}
Summing from $1$ to $j$ with $Q_0 = 0$ yields $Q_j \le 2\eps j$, and hence
\[
\Phi_j \;\le\; \frac{2\eps j}{N - j - 1}, \qquad 0 \le j \le N - 2.
\]

\paragraph{Step 3: the last stretch.} For any integer $1 \le d \le N - 1$, using $G \le 1$ on the final $d + 1$ grid points gives
\begin{align*}
\Loss(\mu) \;\le\; \Phi_N
&\;=\; \Phi_{N-1-d} + \frac{1}{k}\sum_{\ell=N-d}^{N} G(\ell/k) \\
&\;\le\; \frac{2\eps(N - 1 - d)}{d} + \frac{d + 1}{k}.
&&\text{(by Step~2 and $G \le 1$)}
\end{align*}
This is the refined bound. Taking $d = 1$ gives $\Loss(\mu) \le 2/k + 2\eps(N - 2) \le 2/k + 2\eps k v_2$.

For the square-root bound, let $\eps > 0$ and set $d = \lceil k\sqrt{2\eps v_2}\,\rceil$.
\begin{itemize}
\item If $d \le N - 1$, then
\[
\frac{2\eps(N - 1 - d)}{d} \;\le\; \frac{2\eps k v_2}{k\sqrt{2\eps v_2}} \;=\; \sqrt{2\eps v_2},
\qquad
\frac{d + 1}{k} \;\le\; \sqrt{2\eps v_2} + \frac{2}{k}.
\]
\item If $d \ge N$, then $\sqrt{2\eps v_2} > v_2 - 1/k$, so $2/k + 2\sqrt{2\eps v_2} > 2v_2 \ge \Loss(\mu)$.
\end{itemize}
In both cases, $\Loss(\mu) \le 2/k + 2\sqrt{2\eps v_2}$.
\end{proof}

\medskip

\begin{proof}[Proof of Theorem~\ref{thm:family}]
\emph{Step 1: bracketing $\varphi$.} Let $h_j = k/(k - j)$ for $-1 \le j \le k - 1$. Because $x \mapsto k/(k - x)$ is convex, the increments satisfy $h_{j+1} - h_j \ge h_j - h_{j-1}$. We prove by induction that
\begin{equation}
\label{eq:bracket}
h_j \;\le\; \varphi_j \;\le\; 2h_j - h_{j-1}, \qquad 0 \le j \le k - 1 .
\end{equation}
For $j = 0$, we have $\varphi_0 = 1 = h_0 \le 2 - k/(k + 1)$. Assuming~\eqref{eq:bracket} at $j - 1$, the recursion $\varphi_j = 2h_j - \varphi_{j-1}$ yields
\begin{align*}
\varphi_j &\;\ge\; 2h_j - (2h_{j-1} - h_{j-2}) \;\ge\; h_j
&&\text{(by convexity of $h_j$)} \\
\varphi_j &\;\le\; 2h_j - h_{j-1} \;\le\; h_{j+1}
&&\text{(for $j \le k - 2$, by convexity)}
\end{align*}
Thus $\varphi_{j-1} \le h_j \le \varphi_j$ for every $1 \le j \le k - 1$, so $(\varphi_j)$ is nondecreasing and $c = 1/\varphi_m$ satisfies
\[
1 - \frac{m + 1}{k} \;=\; \frac{1}{h_{m+1}} \;\le\; c \;\le\; \frac{1}{h_m} \;=\; 1 - \frac{m}{k}
\qquad (m \le k - 2),
\]
while for $m = k - 1$ the lower bound is $0 < c$. In particular,~\eqref{eq:family} defines a valid distribution function: it is nondecreasing, $F_m(0) = c > 0$, and $c\varphi_j \le c\varphi_m = 1$.

\paragraph{Step 2: utilities.} Write $F_j = \P(\text{bid} \le j/k)$, $F_{-1} = 0$, and $p_j = F_j - F_{j-1}$. Against an opponent with distribution $F_m$, a bid $j/k$ wins outright with probability $F_{j-1}$ and ties with probability $p_j$, so its expected utility is $u_j = (1 - j/k)(F_{j-1} + F_j)/2$. By~\eqref{eq:phirec}, $(\varphi_{j-1} + \varphi_j)/2 = h_j$, which gives
\[
u_0 \;=\; \frac{c}{2},
\qquad
u_j \;=\; \Bigl(1 - \frac{j}{k}\Bigr)\,c\,h_j \;=\; c \quad (1 \le j \le m),
\]
and $u_j = 1 - j/k \le 1 - (m + 1)/k \le c$ for $j > m$. Hence $\max_j u_j \le c$.

\paragraph{Step 3: swap regret.} Because the bids are independent, conditioned on its own bid $j/k$ a bidder faces $F_m$ and earns $u_{\delta(j)}$ under a swap $\delta$. Since $u_j = c$ for all $1 \le j \le m$, its swap regret is
\[
\sum_j p_j\bigl(\max_\ell u_\ell - u_j\bigr)
\;\le\; p_0\Bigl(c - \frac{c}{2}\Bigr)
\;=\; \frac{c^2}{2}.
\]
By symmetry, the same bound holds for the other bidder.

\paragraph{Step 4: loss.} Both bidders have value $1$ and exactly one wins the item, so $U_1(s) + U_2(s) = 1 - r(s)$ on every profile $s$. Thus $\Loss(\mu_m) = 1 - \E[r] = \E[U_1] + \E[U_2]$. Using Step~2 and $p_0 = c$, each bidder earns
\[
\sum_j p_j u_j \;=\; p_0\,\frac{c}{2} + (1 - p_0)\,c \;=\; c - \frac{c^2}{2},
\qquad\text{so}\qquad
\Loss(\mu_m) \;=\; 2c - c^2.
\]
\end{proof}

\medskip

\begin{proof}[Proof of Theorem~\ref{thm:frontier}]
The upper bound is Theorem~\ref{thm:upper} together with $\Loss(\mu) \le v_2$. For the lower bound, all three constructions use $n = 2$ and $v_1 = v_2 = M$; the case $M = 0$ is trivial.

\emph{Case 1: $\eps \ge M/2$ or $M = 1/k$.}
If both bidders bid zero, each earns $M/2$, while the best alternative bid (to $1/k$) earns $\max\{M - 1/k, 0\}$. Thus the swap regret is at most $M/2$ (and zero when $M = 1/k$, where staying at $0$ earns $1/(2k) > 0$), while the revenue loss is $M$. Hence $\Loss^* = M$.

\emph{Case 2: $M \ge 2/k$ and $\eps < M/2$.}
First, both bidders bidding $M - 2/k$ is an exact Nash equilibrium with loss $2/k$, since each earns $1/k$ and deviating to $M - 1/k$ also earns $1/k$.

For the square-root term, let $N = kM \ge 2$ and rescale bids via $j/k \mapsto j/N$ to the unit-value auction on grid $1/N$. Every utility scales by $M$, so an $(\eps/M)$-CE of the rescaled auction is an $\eps$-CE of the original with $M$ times the loss. Setting $\eps' = \eps/M \in [0, 1/2)$, it suffices to construct an $\eps'$-CE on grid $1/N$ with loss at least
\[
2\sqrt{2\eps'} - 2\eps' - \frac{4}{N}.
\]
Let $y = \sqrt{2\eps'} \in [0, 1)$, and write $c_m$ for the constant of Theorem~\ref{thm:family} on grid $1/N$. If $y < 2/N$, the target bound is negative and holds trivially. Otherwise $c_{N-2} \le 2/N \le y$, so the smallest index $m^*$ with $c_{m^*} \le y$ exists.

If $m^* = 0$, then $c_0 = 1 = y$ and $\mu_0$ achieves loss $1 = 2y - y^2$ with swap regret at most $1/2 = \eps'$. If $m^* \ge 1$, then $c_{m^*-1} > y$ by minimality, and Theorem~\ref{thm:family} gives
\begin{align*}
c_{m^*}
&\;\ge\; 1 - \frac{m^* + 1}{N}
&&\text{(by Theorem~\ref{thm:family})} \\
&\;\ge\; c_{m^*-1} - \frac{2}{N} \;>\; y - \frac{2}{N}
&&\text{(since $c_{m^*-1} \le 1 - (m^* - 1)/N$)}
\end{align*}
Hence $\mu_{m^*}$ is a $(c_{m^*}^2/2)$-CE, and therefore an $\eps'$-CE. Let $f(x) = 2x - x^2$, which is increasing on $[0, 1]$. Setting $h = 2/N$ (so $y \ge h$), the loss of $\mu_{m^*}$ satisfies
\begin{align*}
f(c_{m^*})
&\;\ge\; f(y - h) \\
&\;=\; f(y) - 2h(1 - y) - h^2 \\
&\;\ge\; f(y) - 2h \;=\; 2y - y^2 - \frac{4}{N}
&&\text{(since $h \le 2y$)}
\end{align*}
Undoing the $M$-scaling gives $\Loss^* \ge \max\{2/k, 2\sqrt{2M\eps} - 2\eps - 4/k\}$. This maximum is at most $M$, because $2/k \le M$ and $2\sqrt{2M\eps} - 2\eps$ increases in $\eps$ up to $M/2$, where it equals $M$. Combining Cases~1 and~2 yields the lower bound in Theorem~\ref{thm:frontier}.

\emph{Two-sided estimates.}
For the upper constant, $2\sqrt{2M\eps} \le 2\sqrt{2}\,\sqrt{M\eps}$ gives $\Loss^* \le 2\sqrt{2}\,\Psi$.

For the lower constant, if $\Loss^* = M$ then $\Loss^* \ge \Psi$. Otherwise $M \ge 2/k$ and $\eps < M/2$, so $2\eps < \sqrt{2M\eps}$. Writing $x = \sqrt{M\eps}$, we have $\Loss^* \ge \max\{2/k, \sqrt{2}\,x - 4/k\}$.
\begin{itemize}
\item If $x \le 5/k$, then $2/k \ge (1/k + x)/3$.
\item If $x > 5/k$, then $4/k < (4/5)x$ and $1/k < (1/5)x$, so
\begin{align*}
\sqrt{2}\,x - \frac{4}{k}
&\;\ge\; \Bigl(\sqrt{2} - \frac{4}{5}\Bigr)x \\
&\;\ge\; \frac{1}{3} \cdot \frac{6}{5}\,x \;\ge\; \frac{1}{3}\Bigl(\frac{1}{k} + x\Bigr)
&&\text{(since $\sqrt{2} - 4/5 > 2/5$)}
\end{align*}
\end{itemize}
The final asymptotic estimate combines $\Loss^* \le 2/k + 2\sqrt{2M\eps}$ with $\Loss^* \ge 2\sqrt{2M\eps} - 2\eps - 4/k$.
\end{proof}

\medskip

\begin{proof}[Proof of Corollary~\ref{cor:learning}]
The empirical distribution is an $(R(T)/T)$-CE, so the first claim follows immediately from Theorem~\ref{thm:upper}. With $\eps_T = C\sqrt{k\log k / T}$, the two terms in the minimum satisfy
\begin{align*}
2\sqrt{2v_2\eps_T} \;\le\; \eta
&\iff \eps_T \;\le\; \frac{\eta^2}{8v_2}
\iff T \;\ge\; \frac{64\,C^2 v_2^2\, k\log k}{\eta^4}, \\
2kv_2\eps_T \;\le\; \eta
&\iff \eps_T \;\le\; \frac{\eta}{2kv_2}
\iff T \;\ge\; \frac{4\,C^2 v_2^2\, k^3\log k}{\eta^2}.
\end{align*}
Taking the smaller of the two thresholds gives the stated round complexity.
\end{proof}

\section{Values off the grid}
\label{app:offgrid}

Following \citet{ipsen2026revenue}, we assumed $v_i \in \Bk$. If the values are arbitrary reals in $[0, 1]$ and $S_i = \{b \in \Bk : b \le v_i\}$, Theorem~\ref{thm:upper} holds with $2/k$ replaced by $(2 + \theta)/k$, where $\theta = kv_2 - \lfloor kv_2 \rfloor \in [0, 1)$.

Indeed, Step~1 of Theorem~\ref{thm:upper} is unchanged for $b \in \Bk$ with $b \le v_2$. Setting $N' = kv_2$, $N = \lfloor N' \rfloor$, and $Q_j = (N' - j - 1)\,\Phi_j$ ($1 \le j \le N$), the exact same recursion gives
\begin{align*}
Q_j - Q_{j-1} &\;\le\; 2\eps
&&\text{(by~\eqref{eq:key} at $b = j/k$)} \\
\Phi_j &\;\le\; \frac{2\eps j}{N' - j - 1}
&&\text{(summing $1$ to $j \le N - 2$)} \\
\Loss(\mu) &\;\le\; \E\bigl[(v_2 - r)^+\bigr] \;\le\; \Phi_N + \frac{\theta}{k}.
&&\text{(since $v_2 = N/k + \theta/k$)}
\end{align*}
Applying Step~3 to $\Phi_N$ with $2\eps(N - 1 - d)/(N' - N + d) \le 2\eps k v_2 / d$ completes the bound. The construction of Theorem~\ref{thm:family} needs no change because its values already lie on the grid.

\section{Proof of Theorem~\ref{thm:tied}}
\label{app:tied}

Throughout part~(a), $\lambda \in (0, 1]$ is one of the two values in the statement; in parts~(b) and~(c), $\lambda = 1/(t-1)$, so $1 + \lambda = t/(t-1)$. We use the elementary inequality, which follows from the concavity of $x \mapsto x^\lambda$,
\begin{equation}
\label{eq:bern}
(1 - x)^\lambda \le 1 - \lambda x \qquad (0 \le x \le 1).
\end{equation}

\subsection{Part (a)}

Let $w = v_t$, so that $v_i \ge w$ for $i \le t$; if $w = 0$ there is nothing to prove. Choose weights $\beta_i \in (0, 1]$ for $i \le t$: either $\beta_i = 1$ for all $i$, or $\beta_i = w/v_i$. In both cases $\beta_1 \le \beta_i$ and
\begin{equation}
\label{eq:weights}
\beta_i(v_i - x) \le \beta_1(v_1 - x) \qquad \text{for } i \le t \text{ and } 0 \le x \le w,
\end{equation}
since $v_i \le v_1$ in the first case and $\beta_i(v_i - x) = w - \beta_i x$ in the second. With $B = \sum_{i \le t}\beta_i$ we have $\beta_1/(B - \beta_1) = \lambda$, where $\lambda = 1/(t-1)$ for equal weights and $\lambda = \lambda_v$ for $\beta_i = w/v_i$. Since $B - \beta_1 \ge (t-1)\beta_1$, we have $\lambda \le 1/(t-1) \le 1$, and $B/(B - \beta_1) = 1 + \lambda$.

Fix $b \in \Bk$ with $b \le w$, so $b \in S_i$ for every $i \le t$. As in Step~1 of the proof of Theorem~\ref{thm:upper}, the swap $\delta_b(s_i) = \max\{s_i, b\}$ gives, for each $i \le t$,
\[
\E\bigl[U_i(\delta_b(s_i), s_{-i}) - U_i(s)\bigr]
\;\ge\;
\E\bigl[\mathbf{1}[r < b]\,(v_i - b - U_i(s))\bigr].
\]
On the event $r < b$, every winner $i$ has $v_i - r \ge 0$ and the winners' shares sum to at most $1$, so~\eqref{eq:weights} with $x = r$ gives $\sum_{i \le t} \beta_i U_i(s) \le \beta_1(v_1 - r)$. Using $\beta_i(v_i - b) \ge \beta_i(w - b)$ for $i \ge 2$, on the event $r < b$ we obtain
\begin{align*}
\sum_{i \le t}\beta_i(v_i - b) - \sum_{i \le t}\beta_i U_i(s)
&\;\ge\; \beta_1(v_1 - b) + (B - \beta_1)(w - b) - \beta_1(v_1 - r) \\
&\;=\; (B - \beta_1)(w - b) - \beta_1(b - r).
\end{align*}
Multiplying the $t$ swap inequalities by $\beta_i$, summing over $i \le t$, applying Definition~\ref{def:ce}, and dividing by $B - \beta_1$ gives
\begin{equation}
\label{eq:keyt}
(w - b)\,G(b) \;\le\; (1 + \lambda)\eps + \lambda\,\Phi(b)
\qquad \text{for all } b \in \Bk,\ b \le w .
\end{equation}
For $t = 2$, equal weights, and $w = v_2$, this recovers~\eqref{eq:key}.

The constant term in~\eqref{eq:keyt} determines the leading constant in the loss. To retain it, write
\[
 N=kw,\qquad \Phi_j=\Phi(j/k),\qquad A=(1+\lambda^{-1})\eps,\qquad Z_j=\Phi_j+A.
\]
For $N\le1$ the loss relative to $w$ is at most one grid step. Otherwise, at $b=j/k$, equations~\eqref{eq:phi} and~\eqref{eq:keyt} give
\[
 (N-j)(Z_j-Z_{j-1})\le\lambda Z_j.
\]
For $1\le j\le N-2$, the factors telescope after applying~\eqref{eq:bern}:
\begin{align*}
 Z_j &\le \frac{N-j}{N-j-\lambda}Z_{j-1}
 \le \left(\frac{N-j}{N-j-1}\right)^\lambda Z_{j-1} \\
 &\le A\left(\frac{N-1}{N-j-1}\right)^\lambda .
\end{align*}
Here $Z_0=A$. Stop $d+1$ steps from the end and bound each remaining increment by $1/k$. For $1\le d<N$ this gives
\begin{equation}\label{eq:phit}
 w-\E[r]\le\Phi_N\le \frac{d+1}{k}+A\left[\left(\frac{N-1}{d}\right)^\lambda-1\right].
\end{equation}
For $\eps=0$ take $d=1$. Otherwise balance the two positive terms by choosing
\[
 \kappa=(Aw^\lambda)^{1/(1+\lambda)},\qquad d=\lceil k\kappa\rceil .
\]
If $d<N$, the first term is at most $\kappa+2/k$ and the second at most $A(w/\kappa)^\lambda=\kappa$. Otherwise $w<\kappa+1/k$. This proves part~(a).

\subsection{Part (b)}

Let $n = t$ with all values $1$, and let $h_j = k/(k-j)$ for $-1 \le j \le k-1$. For $x, y \ge 0$ let
\[
g(x, y) = \frac1t\sum_{l=0}^{t-1} y^l x^{t-1-l}.
\]
It is continuous, nondecreasing in each argument and strictly increasing in $y$, with $g(x, x) = x^{t-1}$ and, by the inequality of arithmetic and geometric means, $g(x, y) \ge (xy)^{(t-1)/2}$.

\paragraph{Shares.}
Suppose the other $t - 1$ bidders bid independently with distribution function $F$, and write $F_{-1} = 0$. A bid $j/k$ wins against $l$ tied opponents with probability $1/(l+1)$, so its expected share is
\[
\sum_{l=0}^{t-1}\binom{t-1}{l}\frac{p^l F_{j-1}^{t-1-l}}{l+1} = \frac{F_j^t - F_{j-1}^t}{t\,p} = g(F_{j-1}, F_j), \qquad p = F_j - F_{j-1} > 0,
\]
and $F_{j-1}^{t-1} = g(F_{j-1}, F_{j-1})$ when $p = 0$. Its expected utility is $u_j = (1 - j/k)\,g(F_{j-1}, F_j)$.

\paragraph{The recursion.}
Fix $c \in (0, 1]$ and let $q_j = (c\,h_j)^\lambda$. Since $\log q_j = \lambda(\log c - \log(1 - j/k))$ is convex in $j$, we have $q_{j-1}q_{j+1} \ge q_j^2$. Set $\psi_0 = c^\lambda = q_0$, and for $j \ge 1$ let $\psi_j$ be the unique $y \ge \psi_{j-1}$ solving $g(\psi_{j-1}, y) = c\,h_j$. We prove by induction that for $0 \le j \le k - 2$, $\psi_j$ is well defined and
\begin{equation}
\label{eq:brackett}
q_j \;\le\; \psi_j \;\le\; q_{j+1}.
\end{equation}
For $j = 0$, this holds since $q_0 \le q_1$. Assume~\eqref{eq:brackett} at $j - 1$ ($1 \le j \le k - 2$). Then:
\begin{itemize}
\item $g(\psi_{j-1}, \psi_{j-1}) = \psi_{j-1}^{t-1} \le q_j^{t-1} = c\,h_j$, so $\psi_j$ exists and satisfies $\psi_j \ge \psi_{j-1}$.
\item $c\,h_j = g(\psi_{j-1}, \psi_j) \le \psi_j^{t-1}$, so $\psi_j \ge q_j$.
\item Finally, for the upper bracket $\psi_j \le q_{j+1}$,
\begin{align*}
g(\psi_{j-1}, q_{j+1})
&\;\ge\; g(q_{j-1}, q_{j+1})
&&\text{(since $\psi_{j-1} \ge q_{j-1}$)} \\
&\;\ge\; (q_{j-1}q_{j+1})^{(t-1)/2}
&&\text{(by AM--GM)} \\
&\;\ge\; q_j^{t-1} \;=\; c\,h_j \;=\; g(\psi_{j-1}, \psi_j).
&&\text{(by log-convexity of $q_j$)}
\end{align*}
\end{itemize}
In particular, $\psi_0 \le \psi_1 \le \dots \le \psi_{k-2}$.

\paragraph{Choice of $c$.}
Fix $m \in \{0, \dots, k - 2\}$. Each $\psi_j$ depends continuously on $c$, since each step inverts a continuous, strictly increasing function of $y$. At $c = 1/h_m$,~\eqref{eq:brackett} gives $\psi_m \ge q_m = 1$; at $c = 1/h_{m+1}$, it gives $\psi_m \le q_{m+1} = 1$. By the intermediate value theorem, there exists $c$ with $\psi_m = 1$ satisfying
\[
1 - \frac{m + 1}{k} \;=\; \frac{1}{h_{m+1}} \;\le\; c \;\le\; \frac{1}{h_m} \;=\; 1 - \frac{m}{k}.
\]
Setting $F_j = \psi_j$ for $j < m$ and $F_j = 1$ for $j \ge m$ defines a valid distribution function on $\{0, \dots, m/k\}$ with $F_0 = c^\lambda$.

\paragraph{Swap regret.}
When all $t$ bidders bid independently from $F$, the expected utilities are
\[
u_0 \;=\; g(0, c^\lambda) \;=\; \frac{c}{t},
\qquad
u_j \;=\; \Bigl(1 - \frac{j}{k}\Bigr)\,c\,h_j \;=\; c \quad (1 \le j \le m),
\]
and $u_j = 1 - j/k \le 1 - (m + 1)/k \le c$ for $j > m$. As in Step~3 of Theorem~\ref{thm:family}, each bidder's swap regret is at most
\[
F_0\Bigl(c - \frac{c}{t}\Bigr) \;=\; \frac{t - 1}{t}\,c^{1+\lambda}.
\]

\paragraph{Loss.}
All $t$ bidders have value $1$ and exactly one of them receives the item, so $\sum_{i \le t} U_i(s) = 1 - r(s)$ for every profile. Hence the loss $1 - \E[r]$ equals the total expected utility. With $p_j = F_j - F_{j-1}$, each bidder's expected utility is
\[
\sum_j p_j u_j = F_0\,\frac ct + (1 - F_0)\,c = c - \frac{t-1}{t}\,c^{1+\lambda}, \qquad\text{so}\qquad \Loss = tc - (t-1)\,c^{t/(t-1)} .
\]
For $t = 2$ the recursion is $\psi_j = 2c\,h_j - \psi_{j-1}$, so $\psi_j = c\,\varphi_j$ and $F$ is the distribution $F_m$ of Theorem~\ref{thm:family}.

\subsection{Part (c)}

For the upper bound take equal weights, so $A=t\eps$. Unlike the balancing choice in part~(a), the minimizing scale $y$ accounts for the exponent of the second term:
\[
 t\eps(w/y)^\lambda=(t-1)y\qquad (\eps>0).
\]
For $N\ge2$ and $\eps>0$, set $d=\lceil ky\rceil$. If $d<N$,~\eqref{eq:phit} gives
\[
 w-\E[r]\le y+2/k+(t-1)y-t\eps=ty-t\eps+2/k.
\]
Otherwise $w<y+1/k$ and $ty-t\eps\ge y$ since $y\le w$. For $N\le1$ use the bound $w$; for $\eps=0$ use part~(a).

For the lower bound, divide bids and values by $w$. The unit-value auction has grid step $1/N$ and regret budget $\eps/w$. Both utilities and loss scale back by $w$, so it suffices to prove the claim for $w=1$. If $N=1$, bidding the common value is an equilibrium and the lower bound is nonpositive. In the unit-value proof below $k$ denotes the rescaled grid denominator.

Write $c_m$ for the constant of part~(b), $\eps(c) = ((t - 1)/t)\,c^{1+\lambda}$, and $f(x) = tx - (t - 1)x^{1+\lambda}$. Then $f(y)=ty-t\eps$ and
\[
0 \;\le\; f'(x) \;=\; t(1 - x^\lambda) \;\le\; t,
\]
so $f$ is nondecreasing and $t$-Lipschitz. By definition of $y$, we have $\eps(y) = \eps$ and $y \le 1$. Moreover, part~(b) gives $c_m \in [1 - (m + 1)/k,\; 1 - m/k]$, hence $c_{m-1} - c_m \le 2/k$.

If $y < 2/k$, then $f(y) \le ty < 2t/k$ and the bound holds trivially. Otherwise $c_{k-2} \le 2/k \le y$, so the smallest index $m^*$ with $c_{m^*} \le y$ exists.
\begin{itemize}
\item If $m^* = 0$, then $c_0 = 1 = y$ and $\eps = (t - 1)/t$; the all-zero profile ($m = 0$) has loss $1 = f(1)$.
\item If $m^* \ge 1$, then $c_{m^*-1} > y$ by minimality, so $c_{m^*} \ge c_{m^*-1} - 2/k > y - 2/k \ge 0$. The distribution of part~(b) is an $\eps(c_{m^*})$-CE, hence an $\eps$-CE, and its revenue loss satisfies
\begin{align*}
f(c_{m^*})
&\;\ge\; f\Bigl(y - \frac{2}{k}\Bigr)
&&\text{(since $f$ is nondecreasing)} \\
&\;\ge\; f(y) - \frac{2t}{k}.
&&\text{(since $f' \le t$ on $[0, 1]$)}
\end{align*}
\end{itemize}

Finally, if $\eps>(t-1)w/t$, all bidders can bid zero. Each earns $w/t$ and can earn at most $w$ by deviating, so the loss is exactly $w$.

\section{Two bidders with unequal values}\label{app:unequal}

\begin{proof}[Proof of Theorem~\ref{thm:unequal}]
Write $N=kw$. We first bound the probability that the price falls below each grid point short of $w$. The last step needs a separate argument: losing even one full grid step in the bound would obscure the behavior at small regret.

\emph{A bid-dependent deviation.} Fix a grid point $0<b<w$. Bidder 2 raises bids below $b$ to $b$. Bidder 1 does the same with probability
\[
 \alpha(s_1)=\frac{w-s_1}{V-s_1}\qquad (s_1<b).
\]
A single uniform draw selects a deterministic map by comparing the draw to each such probability. Thus Definition~\ref{def:ce} bounds each bidder's expected gain by $\eps$, with the opponent unchanged.

Neither deviation loses when $r\ge b$. When $r<b$, the weight converts bidder 1's surplus to that of a bidder with value $w$. Indeed, whenever bidder 1 wins a share its bid equals $r$, so even in a tie
\[
 \alpha(s_1)U_1(s)+U_2(s)=w-r.
\]
Since $\alpha$ is decreasing, the sum of the two gains on this event is at least
\[
 \alpha(r)(V-b)+(w-b)-(w-r)=(w-b)-\alpha(r)(b-r).
\]
Taking expectations gives
\begin{equation}\label{eq:randomfloor}
 (w-b)G(b)\le 2\eps+\E[\alpha(r)(b-r)\mathbf 1_{\{r<b\}}],
\end{equation}
where the integrand is zero outside the event.

Set $b=jh$ and $Y_j=(w-jh)G(jh)$. On $r<b$, use $b+h\le w$ to obtain
\begin{align*}
 \Delta\alpha(r)(b-r)&\le(w-r)(b-r)\\
 &\le (b-r)(2w-r-b-h)=2h\sum_{r<\ell h\le b}(w-\ell h).
\end{align*}
With $q=2h/\Delta\le1/2$, substitution in~\eqref{eq:randomfloor} gives
\[
 (1-q)Y_j\le2\eps+q\sum_{\ell=1}^{j-1}Y_\ell .
\]
Induction by summing the geometric series, followed by $-\log(1-q)\le2q$, yields
\[
 Y_j\le 2\eps(1-q)^{-j}\le C\eps,\qquad C=2e^{4w/\Delta},\qquad 1\le j<N.
\]
Combining this with $G\le1$ and reversing the order of summation gives
\[
 P:=\Phi(w-h)\le Ch\sum_{m=1}^{N-1}\min\{1,\eps/(mh)\}=CS.
\]

\emph{The last grid step.} Write $D=\Phi(w)$. If $\eps>h$, then $S\ge h$ and $D\le P+h$ suffices. Otherwise split the event $r=w-h$ according to whether bidder 2 loses ($A$) or bids the price ($B$). Then
\[
 D=P+hG(w-h)+h\P(A)+h\P(B).
\]
On $A$, raising bidder 2's bid to $w-h$ gains $h/2$ by tying. On $B$, raising bidder 1's bid to $w$ wins outright instead of receiving at most half the item. Elsewhere, a floor costs at most the positive part of the difference between the floor and the price. Thus the two floor deviations give
\begin{align*}
 \eps &\ge (h/2)\P(A)-P,\\
 \eps &\ge (\Delta/2)\P(B)-D.
\end{align*}
Since $hG(w-h)\le P$ and $S\ge\eps$ in this case,
\[
 D\le4P+2\eps+q(\eps+D)\quad\Longrightarrow\quad
 \Loss(\mu)\le D\le8P+5\eps\le(8C+5)S.
\]

\emph{Independent bids.} We make bidder 1 indifferent among all positive bids up to $w$. Give bidder 2 the distribution~\eqref{eq:family} with grid denominator $K=kV$ and top index $N<K$, scaling bids by $V$. Write $F_i(x)=\P(s_i\le x)$. By~\eqref{eq:bracket} and the payoff calculation in Theorem~\ref{thm:family},
\[
 F_2(0)=1/\varphi_N\ge (\Delta-h)/V.
\]
Each positive bid up to $w$ earns bidder 1 exactly $V/\varphi_N$. Zero pays half as much and larger bids pay at most $\Delta-h$. Independently choose bidder 1's bid with
\[
 F_1(jh)=\begin{cases}
 0 & j=0,\\
 \min\{1,\eps/(w-jh)\} & 1\le j<N,\\
 1 & j\ge N.
 \end{cases}
\]
Bidder 1 has zero regret. Against this distribution, every bid $b<w$ earns bidder 2 at most $(w-b)F_1(b)\le\eps$, and $w$ earns zero. Independence gives the same bound conditional on each recommendation. Both bids are at most $w$, so
\[
 \Loss(\mu)=h\sum_{j=0}^{N-1}F_1(jh)F_2(jh)\ge F_2(0)S.
\]
Finally, for $0<\eps\le w$, set $a=\min\{N-1,\lfloor\eps/h\rfloor\}$. Then
\[
 S=ah+\eps\sum_{m=a+1}^{N-1}\frac1m .
\]
Below one grid step $a=0$. Otherwise $ah$ lies between $\eps/2$ and $\eps$. Comparing the harmonic sum with the integral of $1/x$ gives the stated rate.
\end{proof}

\end{document}